\documentclass[10pt,twocolumn,letterpaper]{article}
\usepackage[pagenumbers]{cvpr}
\usepackage{amsmath,amssymb,bm,booktabs,multirow,graphicx,xcolor}
\usepackage{array}
\newcolumntype{I}{!{\textcolor{black!30}{\vrule width 0.4pt}}}
\newcommand{\tablerules}{\setlength{\aboverulesep}{0pt}\setlength{\belowrulesep}{0pt}\renewcommand{\arraystretch}{1.2}}
\definecolor{ink}{HTML}{18344A}
\definecolor{teal}{HTML}{006D70}
\definecolor{rust}{HTML}{A24C1B}
\usepackage[breaklinks,colorlinks,allcolors=teal]{hyperref}

\def\confName{}
\def\confYear{}
\newcommand{\x}{\bm{x}}
\newcommand{\n}{\bm{n}}
\newcommand{\vu}{\bm{u}}
\newcommand{\vv}{\bm{v}}
\newcommand{\vz}{\bm{z}}
\newcommand{\vy}{\bm{y}}
\newcommand{\vf}{\bm{f}}

\title{Understanding and Computing Spatial Frequency Masks in SASNet}
\author{Haoan Feng}
\begin{document}
\maketitle
\begin{abstract}
SASNet learns spatial masks that attenuate high-frequency features in smooth regions of an image while retaining them in textured areas. Learning these masks requires evaluating and differentiating a second network at every training step. We propose to compute the input masks once from the target photograph. Since sine layers generate harmonics, lower input bands can reproduce detail beyond their nominal frequency range. We estimate this range from networks fitted to six photographs and use the local amplitude of finer detail to set the gain of each successive band. With the hidden gates held fixed, our masks improve whole-image PSNR over an unmasked backbone by 3.33\,dB on Kodak at width 128, compared with 3.74\,dB for learned input masks. On 22 held-out images, the average advantage of learning the masks decreases from 0.84\,dB at width 128 to 0.08\,dB at widths 192 and 256, with greater uncertainty near smooth boundaries. Against the released grid implementation with fixed hidden gates, precomputation reduces GPU time per step by 42\% at width 128 and 28\% at width 256. Replaying recorded masks suggests that their evolution during fitting contributes to the advantage of joint optimization at width 128.
\end{abstract}

\section{Introduction}

A photograph often contains both fine texture and large regions of nearly uniform color. When fitting the photograph with a sinusoidal representation network (SIREN)~\cite{sitzmann2020implicit}, increasing the range of input frequencies helps resolve individual roof tiles or blades of grass. The same network may introduce high-frequency oscillations in the adjacent sky. Such errors are particularly conspicuous on smooth surfaces, even when they contribute little to the mean squared error of the image.

In our earlier work on spatially adaptive sinusoidal networks (SASNet)~\cite{feng2026sasnet}, we addressed this frequency leakage by varying the contribution of sinusoidal features across the image. SASNet groups input features by frequency and assigns a spatial mask to each group of high-frequency features. The mask can attenuate a group over the sky while preserving its contribution along a roofline. A second network predicts these masks from spatial coordinates. Learning the masks together with the image representation allows them to adapt throughout fitting, but requires evaluating and differentiating the second network at every iteration for every new image.

\begin{figure*}[t]
\centering
\includegraphics[width=\linewidth]{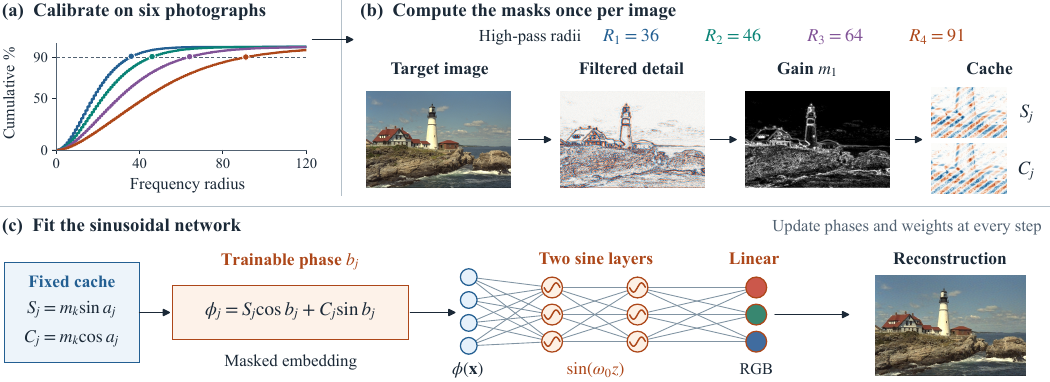}
\caption{\textbf{Computing spatial masks before fitting SASNet.} (a) Each dot marks the radius containing 90\% of the modeled nonconstant power from bands $B_0$ through $B_{k-1}$. (b) We reuse these four radii on a new photograph. For Kodak 21 we show the signed detail above $R_1$ and the gain $m_1$ computed from its local amplitude. The insets show a pair of cached features. (c) Each step updates the phases and network weights. The cache and hidden gates stay fixed.}
\label{fig:overview}
\end{figure*}

The target photograph is already available before training. Can we measure the local amplitude of its fine detail and use it to compute the masks once, dispensing with the mask network during fitting?

The difficulty lies in deciding which input frequencies a given detail requires. A sinusoidal network can generate fine oscillations by combining features of much lower frequencies~\cite{yuce2022structured}. Furthermore, the effect of changing a mask depends on the weights that combine these features. A strong high-frequency response in the image consequently tells us little on its own about how much to open a particular input band.

We propose to estimate how far the lower input bands extend into the output spectrum of a network fitted to natural images. As illustrated in Figure~\ref{fig:overview}, we first use the weights of networks fitted to a small collection of photographs to estimate a frequency radius for each subset of lower bands. For a new image, we measure the local amplitude of detail above each radius and use it to set the gain of the next band. The resulting masks can be incorporated into the input features before training. We study the input masks in isolation, keeping the hidden gates of SASNet fixed.

On held-out photographs, the two wider backbones achieve similar mean whole-image PSNR with either type of mask. For a narrower network the advantage of learning the masks is more pronounced. We investigate whether the final spatial distribution of the learned gains is sufficient to explain this improvement, or whether their evolution during optimization also matters.

Our contributions are threefold.
\begin{itemize}
\item We relate the effect of a spatial mask to the local reconstruction error and the response of its frequency band.
\item We compute input masks from a photograph and a set of calibrated radii, removing the mask network when hidden gates are fixed.
\item We measure the quality and cost of fixed masks across widths and test whether learned masks can be reused.
\end{itemize}

\section{Related work}

\paragraph{Frequency representation in coordinate networks.}
An implicit neural representation maps a coordinate to the value of a signal at that position. Networks with rectified linear activations tend to learn low frequencies first~\cite{rahaman2019spectral}. Fourier features~\cite{tancik2020fourier} introduce oscillatory inputs, whereas SIRENs~\cite{sitzmann2020implicit} also use periodic activations in the hidden layers. In the latter case, the output spectrum can extend well beyond the input frequencies. Y\"uce et al.~\cite{yuce2022structured} characterize the resulting dictionary of frequency combinations. Novello et al.~\cite{novello2025tuning} use integer input frequencies to control the spectrum of sinusoidal networks. We adopt their frequency embedding and ask how much output power a subset of its bands is likely to produce at different frequencies.

\paragraph{Spatial adaptation.}
The detail required to fit an image varies with position. SAPE~\cite{hertz2021sape} introduces higher frequencies progressively in regions where the fitting error remains high. SASNet~\cite{feng2026sasnet} learns continuous spatial gains for groups of input and hidden features. Other representations allocate capacity locally through multiscale image blocks, as in MINER~\cite{saragadam2022miner}, or spatially varying contributions of hash-grid levels~\cite{walker2025spatially}. For the input groups of SASNet, a fixed spatial allocation would allow the entire masked embedding to be prepared in advance. We investigate how much of the benefit of adaptive fitting such an allocation retains.

\paragraph{Local image statistics.}
Local energy has long been used to estimate the strength of image detail. For example, Mih\c{c}ak et al.~\cite{mihcak1999low} estimate local statistics of wavelet coefficients to attenuate noise while preserving structure. In our setting, the gain multiplies a group of neural features whose contribution to RGB changes during optimization. We use the estimated spectrum of the lower bands to select the image frequencies from which to measure local energy.

\section{Spatial frequency masks in SASNet}
\label{sec:analysis}

\subsection{What can an input mask control?}

\begin{figure*}[t]
\centering
\includegraphics[width=\linewidth]{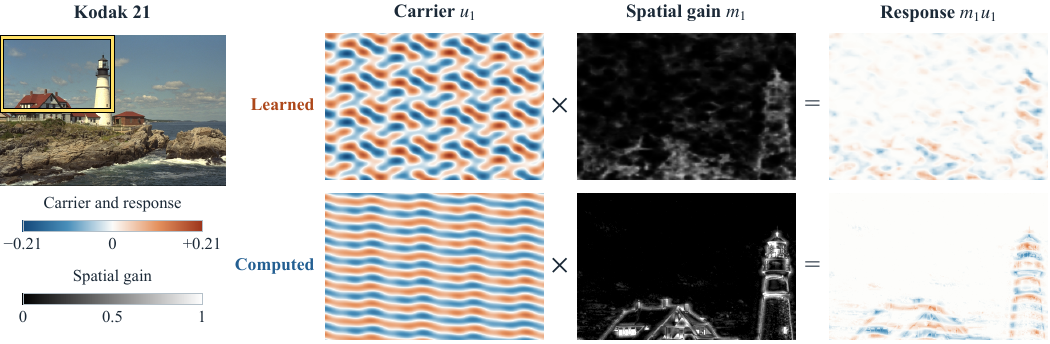}
\caption{\textbf{How a mask changes a carrier.} The outlined crop of Kodak 21 shows the first masked band in two width-128 fits. In each fit we select the hidden unit with the largest weight norm for this band. The same gain would modulate different patterns in the two networks. Both rows use the same scales, with no rescaling of the masks.}
\label{fig:carrier}
\end{figure*}

We fit a network $\vf_\theta$ to a single RGB image $\vy$ by minimizing the mean squared error over its pixel coordinates $\x\in[-1,1]^2$. In SASNet~\cite{feng2026sasnet}, a frequency embedding~\cite{novello2025tuning} maps each position to $w$ sinusoidal features. Feature $j$ has a fixed integer frequency vector $\n_j$, period parameter $P=2.1$ and learnable phase $b_j$. We write its phase before the addition of $b_j$ as $a_j(\x)=2\pi\n_j^\top\x/P$. Features in the same frequency band $B_k$ share a spatial mask $m_k$,
\begin{equation}
 \phi_j(\x)=m_k(\x)\sin(a_j(\x)+b_j),\quad j\in B_k.
 \label{eq:feature}
\end{equation}
Half of the features belong to the low band $B_0$ with $\|\n_j\|_\infty\leq 8$. They remain active everywhere, with $m_0=1$. The remaining bands group maximum norms 9--22, 23--36, 37--51 and 52--65. Each mask takes values in $[0,1]$. Two sine layers of width $w$ with frequency factor $\omega_0=30$ and a linear RGB output follow the embedding.

SASNet obtains the masks from a multiresolution hash grid~\cite{muller2022instant} and a decoder. At each coordinate the decoder maps the grid features to mask values through a sigmoid output. The reconstruction loss updates the grid and decoder along with the sinusoidal network. SASNet also modulates groups of hidden neurons. To isolate the input masks, we multiply the output of each hidden sine layer by $0.5$ in all reconstruction comparisons. The calibration networks use unit gains.

Consider the input to the first hidden sine activation. Let $\bm w_j$ be the column of its weight matrix associated with feature $j$. Collecting terms that share a mask gives
\begin{align}
 \vu_k(\x)&=\sum_{j\in B_k}\bm w_j\sin(a_j(\x)+b_j),\label{eq:carrier}\\
 \vz(\x)&=\vz_0(\x)+\sum_{k=1}^4m_k(\x)\vu_k(\x),\label{eq:mod}
\end{align}
where $\vz_0$ includes the bias and low band. We call the vector field $\vu_k$ the \emph{carrier} of band $k$. Its frequencies, phases and weights define a pattern over the entire image. The mask scales that pattern at each position. For example, setting $m_k(\x)=0.2$ reduces the contribution of this band to one fifth in every hidden unit. It cannot attenuate one orientation in the band while preserving another at the same pixel.

Figure~\ref{fig:carrier} illustrates why visual agreement with a learned mask is a poor objective for mask design. The computed mask follows the outline of the lighthouse closely, whereas the learned mask extends over broader regions. The two masks also multiply different patterns. Even for a given pattern, multiplying the gain by a constant and dividing the corresponding weight columns by the same constant preserves the product whenever the scaled gain remains admissible. We therefore compare the resulting image reconstructions.

\subsection{A local model of the gain}
\label{sec:gain}

What information would we need to choose the gain if the network weights were known? Consider a neighborhood of $\x$ and hold the other bands fixed. Write $\vf_{-k}$ for the network output with band $k$ closed and $\bm r_k=\vy-\vf_{-k}$ for the remaining RGB error. If we open the band by a small amount $t$, the first-order change in the output at a nearby pixel $\bm p$ is
\begin{equation}
 \vf_t(\bm p)-\vf_{-k}(\bm p)\simeq t\vv_k(\bm p),
 \qquad \vv_k(\bm p)=J_{g}(\vz_{-k}(\bm p))\vu_k(\bm p),
\end{equation}
where $\vz_{-k}$ denotes the preactivation with band $k$ closed and $g$ maps the first preactivation to RGB. We denote its Jacobian by $J_g$. The same carrier can thus produce different changes in color as the weights of the later layers evolve.

To estimate a single gain over this neighborhood, let $\langle\bm a,\bm b\rangle_{\x}$ denote the spatially weighted mean of the RGB inner products, with nonnegative weights summing to one. Minimizing $\|\bm r_k-t\vv_k\|_{\x}^2$ over $0\leq t\leq1$ gives, for nonzero residual and response norms,
\begin{equation}
 t^\star=\operatorname{clip}_{[0,1]}
 \left(\rho_k\frac{\|\bm r_k\|_{\x}}{\|\vv_k\|_{\x}}\right),
 \qquad
 \rho_k=\frac{\langle\bm r_k,\vv_k\rangle_{\x}}
 {\|\bm r_k\|_{\x}\|\vv_k\|_{\x}}.
 \label{eq:gain}
\end{equation}
If either norm vanishes, zero is a minimizer. For a nonzero residual, its magnitude alone does not determine the gain. Two residuals of the same energy may favor different gains if only one aligns with the response of the band.

This calculation describes a local change in a single band. A shared decoder can change several bands and distant pixels at once, and the linearization can be inaccurate for large changes. We use the local model to identify what an image-only estimate must approximate. If the network can learn a response aligned with the residual and of comparable amplitude across locations, the gain varies approximately as the local root mean square of the residual. Before fitting, we have neither the residual nor its alignment with the response. We therefore need an estimate of the detail that the lower bands are likely to leave unexplained.

\subsection{Frequencies generated by the lower bands}
\label{sec:reach}

A frequency in the output need not occur in the embedding. Even a single sine applied to a sinusoidal input produces harmonics. With several input waves, the hidden layers generate integer combinations of their frequencies~\cite{yuce2022structured,novello2025tuning}. For instance, an input frequency of 8 along one axis can contribute to an output harmonic at 24. Opening the next band whenever the image contains frequencies above 8 may therefore be unnecessary.

To quantify this effect we consider a network in which only bands $B_0,\ldots,B_{k-1}$ are active, each with unit gain. Let $S_{<k}(\n)$ denote its estimated output power at frequency $\n$. We define the \emph{frequency reach} $R_k$ as the smallest radius $r$ for which
\begin{equation}
 \frac{\sum_{0<\|\n\|_\infty\leq r}S_{<k}(\n)}
 {\sum_{\n\ne\bm 0}S_{<k}(\n)}\geq 0.9 .
 \label{eq:reach}
\end{equation}
Excluding the constant component prevents mean brightness from determining this radius. The percentile describes where a model of the lower bands places most of its power. It does not guarantee accurate reconstruction of a particular image component inside that radius. Conversely, the lower bands can produce some detail outside it.

\section{Computing the masks before fitting}
\label{sec:method}

The local analysis suggests estimating the amplitude of detail that remains after fitting the lower bands. Actually fitting a separate network for each subset of bands would defeat the purpose of precomputing the masks. Instead, we estimate four frequency radii once on a small collection of natural images. For each new photograph we use these radii to measure local detail directly in the image.

\subsection{Calibrating the frequency reach}

To estimate $S_{<k}$ in Eq.~\eqref{eq:reach}, we need the relative power of the harmonics generated by the sine layers. This power depends on the weights. At initialization, the embedding features contribute approximately equally in expectation. After fitting natural images, the weights associated with low frequencies typically have larger magnitudes. The weights of the second sine layer also change, affecting the order of the harmonics that carry appreciable power.

We estimate these two effects from six unmasked networks of width 128 fitted to Kodak images~\cite{kodaksuite}. For each feature we measure the mean squared weight connecting it to the first sine layer. We then model an output frequency as a sum of signed input frequencies, with sampling probabilities proportional to the mean squared weights averaged within each band. The number of terms in the sum depends on the weight magnitudes in both sine layers. The signed sums distribute power across the output spectrum, including frequencies absent from the embedding.

\begin{table}[t]
\centering\small
\tablerules
\setlength{\tabcolsep}{3pt}
\begin{tabular*}{\linewidth}{@{\extracolsep{\fill}}lrIrr@{}}
\toprule
Active bands & Highest input & \multicolumn{2}{c}{Estimated reach}\\
\cmidrule(l){3-4}
 & frequency & Initial & Calibrated\\
\midrule
$B_0$ & 8 & 11 & 36\\
$B_0,B_1$ & 20 & 18 & 46\\
$B_0$ through $B_2$ & 36 & 32 & 64\\
$B_0$ through $B_3$ & 47 & 49 & 91\\
\bottomrule
\end{tabular*}
\caption{\textbf{Frequency reach of the lower bands.} Each row excludes the next band and all higher bands. Frequencies are in embedding units for the width-128 calibration network. The last two columns give the modeled 90th percentile of nonconstant spectral power before and after weight calibration.}
\label{tab:reach}
\end{table}

As Table~\ref{tab:reach} shows, the lowest band alone extends to an estimated radius of 36 after calibration, although its largest input frequency is 8. We therefore use 36 as the reference scale for opening $B_1$. Repeating the calculation gives $R_2=46$, $R_3=64$ and $R_4=91$. The last value exceeds even the highest input frequency of the full embedding. The fourth band can still contribute to such fine detail through harmonics it generates in combination with lower bands.

We treat the four radii as hyperparameters. We keep them fixed across the three widths and both image collections in our evaluation. Transferring the procedure to a different signal domain, such as terrain elevation, would require checking the weight statistics and spatial scales for that domain.

\subsection{Estimating local amplitudes}

\begin{figure*}[t]
\centering
\includegraphics[width=\linewidth]{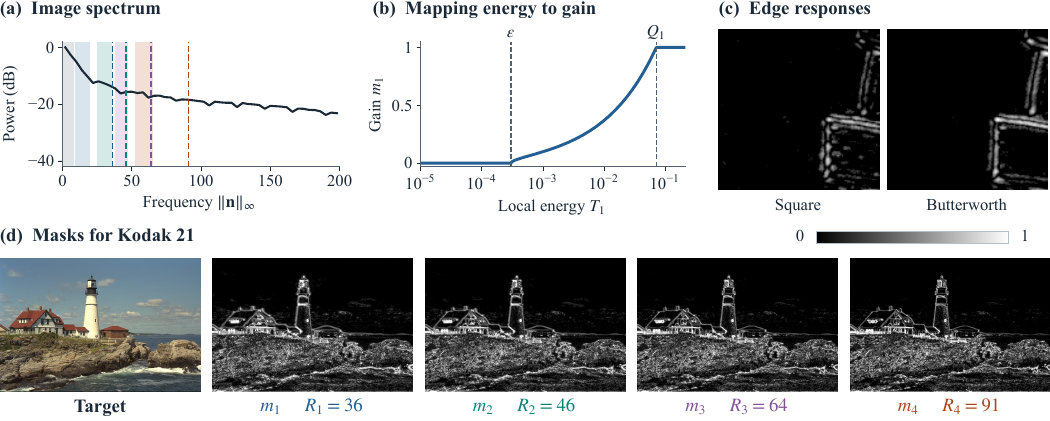}
\caption{\textbf{From frequency reach to spatial gain.} (a) The luminance spectrum of Kodak 21, with input bands shaded and calibrated radii dashed. (b) Gain rises from zero at the energy floor to one at the 99th percentile. (c) At an edge in Kodak 7, the circular Butterworth filter reduces spurious responses from the square cutoff. Both masks use $[0,0.35]$. (d) The four masks of Kodak 21 share a $[0,1]$ scale.}
\label{fig:method}
\end{figure*}

For each band we measure how much image detail lies beyond the corresponding reach. A sharp cutoff on $\|\n\|_\infty$ would follow the square frequency bands used in calibration. However, the resulting spatial filter has oscillatory sidelobes along the coordinate axes. Near a sharp edge these oscillations can activate the mask in an adjacent smooth region, as shown in Figure~\ref{fig:method}. We therefore use the calibrated radii as the half-power frequencies of smooth, circular filters. Along an axis the cutoff stays at $R_k$. Along a diagonal the half-power point moves from $(R_k,R_k)$ to $(R_k,R_k)/\sqrt{2}$, admitting finer-scale responses at lower radial frequencies.

We mirror the image along both axes to reduce discontinuities at its boundaries. For a Fourier frequency $\bm\nu$ in cycles per pixel, we use embedding coordinates $q_i=P N_i\nu_i/2$, where $N_i$ is the original image size along axis $i$. This conversion accounts for the coordinate interval $[-1,1]$ on each axis. We filter each RGB channel with the fourth-order Butterworth high-pass response
\begin{equation}
 H_k(\bm q)=\left[1+(R_k/\|\bm q\|_2)^8\right]^{-1/2},
 \qquad H_k(\bm 0)=0 .
\end{equation}
Let $\bm d_k$ be the three filtered channels after inverse transformation and cropping to the original image. We measure their local mean squared amplitude using a Gaussian kernel $G_\sigma$ with $\sigma=0.5$ pixels,
\begin{equation}
 T_k=G_\sigma * \left(\|\bm d_k\|_2^2/3\right).
 \label{eq:energy}
\end{equation}
The filters overlap, so an edge can activate several masks. The narrow Gaussian preserves localization but can leave oscillations at twice the frequency of a sinusoidal detail.

Even smooth areas of a photograph contain weak variations. Normalizing each map independently can amplify those variations in bands with little energy. We subtract a common floor $\varepsilon=3\times10^{-4}$ for RGB values in $[0,1]$, and let $Q_k$ be the 99th percentile of $T_k$ over the image. Our mask is
\begin{equation}
 m_k(\x)=\sqrt{\operatorname{clip}_{[0,1]}
 \left(\frac{T_k(\x)-\varepsilon}{\max(Q_k-\varepsilon,10^{-15})}\right)} .
 \label{eq:mask}
\end{equation}
The square root converts energy to amplitude, as motivated by Eq.~\eqref{eq:gain}. A pixel with one quarter of the reference energy above the floor receives half gain. If $Q_k\leq\varepsilon$, only pixels above the floor respond and they reach unit gain within $10^{-15}$ of it. In this case even a weak isolated response can saturate. We selected the smoothing scale and filter on development images. The filter order and percentile are fixed design choices. Only the energy maps and their percentiles are recomputed for a new image.

\subsection{Fitting with cached features}

The input frequencies are fixed but the phases $b_j$ remain trainable. We can therefore apply each mask once by caching two arrays per feature at the sampled coordinates,
\begin{align}
 S_j(\x)&=m_k(\x)\sin a_j(\x),\\
 C_j(\x)&=m_k(\x)\cos a_j(\x).
\end{align}
At every iteration the sine addition formula gives
\begin{equation}
 \phi_j(\x)=S_j(\x)\cos b_j+C_j(\x)\sin b_j .
\end{equation}
An unmasked implementation uses the same operations with $m_k=1$. The computed masks require no gradient evaluations, and the grid and decoder can be omitted entirely. This saving applies to repeated optimization on a fixed pixel grid. Reconstructing the image later still requires the spatial gains or equivalent cached features in addition to the fitted weights.

\section{Experiments}

\subsection{Experimental setup}

\begin{table*}[t]
\centering\small
\tablerules
\setlength{\tabcolsep}{3pt}
\begin{tabular*}{\linewidth}{@{\extracolsep{\fill}}lrIrrrIrrrr@{}}
\toprule
& &\multicolumn{3}{cI}{Whole-image PSNR (dB)}&\multicolumn{4}{c}{Computed minus learned (dB)}\\
\cmidrule(lr){3-5}\cmidrule(l){6-9}
Dataset & Width & Unmasked & Computed & Learned & Whole image & Smooth & Boundary & Texture\\
\midrule
\multirow{3}{*}{Kodak} & 128 &29.55 &32.88 &33.29 &$-0.41$ &$-1.31$ &$-1.34$ &$-0.37$\\
&192 &33.29 &37.11 &36.67 &$+0.44$ &$-0.12$ &$-0.28$ &$+0.32$\\
&256 &36.67 &40.23 &39.69 &$+0.54$ &$+0.12$ &$-0.27$ &$+0.23$\\
\midrule
\multirow{3}{*}{Open Images} &128 &--- &34.57 &35.41 &$-0.84$ &$-1.16$ &$-1.17$ &$-0.82$\\
&192 &--- &38.48 &38.56 &$-0.08$ &$-0.19$ &$-0.28$ &$+0.11$\\
&256 &--- &41.23 &41.31 &$-0.08$ &$+0.05$ &$-0.12$ &$+0.43$\\
\bottomrule
\end{tabular*}
\caption{\textbf{Image reconstruction after 5,000 steps.} We average two initializations on 12 Kodak images and 22 held-out Open Images crops. Whole-image PSNR uses the original target. Regional scores use denoised targets with sufficient area in each region. Positive differences favor computed masks. We subtract before rounding. Dashes mark unmeasured scores.}
\label{tab:quality}
\end{table*}

\textbf{Images.} We use the 12 odd-numbered Kodak photographs~\cite{kodaksuite} for development, including the six images used for frequency calibration. To evaluate the fixed settings on new photographs, we use 22 center crops from Open Images~\cite{kuznetsova2020open}. All inputs contain $768\times512$ pixels in landscape or portrait orientation. Each network fits one image. Holding out an image means that it played no role in choosing the mask parameters. Its RGB values are available both for mask computation and for fitting.

\textbf{Compared models.} We compare the same sinusoidal backbone with all input bands open, with masks computed by Eq.~\eqref{eq:mask}, and with input masks learned by joint optimization. We measure gains over the unmasked model only on Kodak. We use the SASNet~\cite{feng2026sasnet} mask branch with ten grid levels spanning resolutions 4 to 256, two features per level and up to $2^{12}$ entries per level. Its decoder has one hidden layer of 48 units. The computed and unmasked models omit this branch. Width always refers to the embedding and both hidden sine layers of the backbone.

\textbf{Optimization.} We fit every pixel at each of 5,000 Adam~\cite{kingma2015adam} steps. The initial learning rates are $10^{-3}$ for the backbone, $5\times10^{-3}$ for the grid and $5\times10^{-4}$ for the decoder, with exponential decay by a factor of ten. At each width we use two weight initializations with one common draw of embedding frequencies. We pair results by image and initialization, average the two differences for each image and then average across images.

\textbf{Evaluation.} We measure peak signal-to-noise ratio (PSNR) against the original image. To distinguish errors on smooth surfaces from errors in texture, we also compute PSNR separately in smooth regions, in a strip up to 12 pixels wide outside them, and in highly textured regions. We use a non-local means reference~\cite{buades2005nonlocal} for these regional scores to reduce the influence of grain. The supplement gives the spectral model, evaluation protocol, results by initialization and additional controls.

\subsection{Reconstruction quality}

Spatial masks improve the reconstruction of natural images even when all four masks remain fixed throughout fitting. As shown in Table~\ref{tab:quality}, at width 128 the computed masks improve PSNR by 3.33\,dB over the unmasked network on Kodak. Joint optimization improves it by 3.74\,dB. In smooth regions, where high-frequency leakage is particularly visible, the corresponding improvements are 6.52 and 7.84\,dB. Thus a substantial part of the improvement is available from the target image before the first weight update.

\begin{figure*}[t]
\centering
\includegraphics[width=\linewidth]{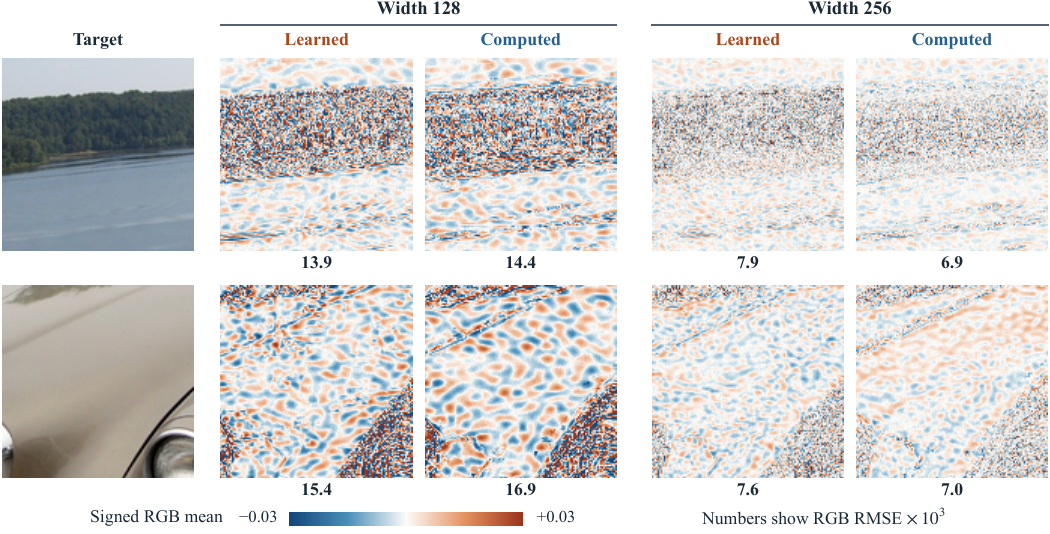}
\caption{\textbf{Reconstruction errors on held-out photographs.} Colors show the channel mean of signed errors against the denoised target, clipped at $\pm0.03$. Numbers give RGB root mean squared error in thousandths. We show the first initialization on the images with median and largest smooth-region improvement from replacing the square cutoff with the circular filter. Each $128\times128$ crop maximizes boundary coverage in its image.}
\label{fig:errors}
\end{figure*}

The remaining difference depends on where we measure it. On the held-out images at width 128, the learned masks improve whole-image PSNR by 0.84\,dB over the computed masks. Their advantage exceeds 1\,dB both in smooth areas and near their boundaries. Figure~\ref{fig:errors} shows how this error appears on a car hood. The computed mask leaves an oscillatory pattern across the paint and a more pronounced stripe along the crease. Increasing the width reduces these errors for both methods.

\subsection{Training efficiency}

Calibration uses six existing checkpoints and is shared across images. For a new image, computing the four masks takes 59.4\,ms on an RTX A5000 at either width. Cache construction takes 6.1 and 12.1\,ms at widths 128 and 256. The combined costs equal 1.64 and 0.96 joint steps, respectively (Table~\ref{tab:cost}).

\begin{table}[t]
\centering\small
\tablerules
\setlength{\tabcolsep}{3pt}
\begin{tabular*}{\linewidth}{@{\extracolsep{\fill}}llIrr@{}}
\toprule
Frequency & Operation & $w=128$ & $w=256$\\
\midrule
\multirow{2}{*}{Once} & Masks & 59.4 & 59.4\\
& Feature cache & 6.1 & 12.1\\
\midrule
\multirow{3}{*}{Per step} & Unmasked & 23.34 & 53.83\\
& Computed masks & 23.36 & 53.81\\
& Learned masks & 40.05 & 74.79\\
\bottomrule
\end{tabular*}
\caption{\textbf{Cost of fitting one image (ms).} Step times on Kodak 5 are medians of three interleaved measurements of 100 full-image steps on an RTX A5000. All models use the same fixed hidden gates. One-time costs use Kodak 21 and exclude dataset calibration.}
\label{tab:cost}
\end{table}

Once the cache is available, a step with computed masks takes essentially the same time as an unmasked step. With fixed hidden gates, precomputation reduces step time relative to the released grid implementation by 42\% at width 128 and 28\% at width 256. The backward pass through the grid and decoder alone accounts for 9.2 and 10.5\,ms, respectively. 

A faster implementation of the grid would reduce the time advantage of precomputation. To examine this case, we estimated the number of joint updates affordable in the time required for 5,000 updates with computed masks, substituting the measured cost of a fused grid for the original grid cost. On Kodak at width 128 this allows 3,454 joint updates. The whole-image scores then differ little, although joint optimization retains a 1.2--1.4\,dB advantage in smooth regions and at their boundaries. At width 256, the network with computed masks gains about 0.9\,dB overall after 5,000 steps compared with 3,998 steps of joint training. At width 256, computed masks already lead by 0.54\,dB at equal steps on Kodak. The estimated budget adds about 0.36\,dB to that difference.

\subsection{Effect of backbone width}
\label{sec:width}

On Open Images, widening the backbone from 128 to 192 reduces the mean whole-image deficit from 0.84 to 0.08\,dB. At width 256 the deficit remains 0.08\,dB, even though computed masks give higher PSNR on 12 of 22 images. The mean advantage of computed masks at both larger widths on Kodak thus does not carry over to the held-out set.

\begin{figure}[t]
\centering
\includegraphics[width=\linewidth]{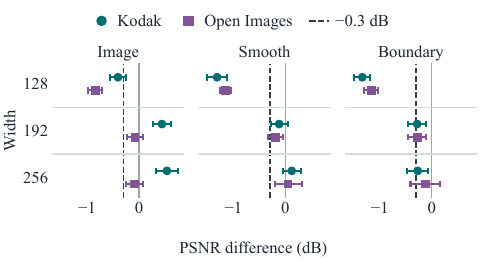}
\caption{\textbf{Effect of width on reconstruction quality.} Points show computed minus learned PSNR. Bars extend one standard error over images on each side. For a score to meet the prescribed tolerance, the left end of its bar must lie on or to the right of the dashed line.}
\label{fig:width}
\end{figure}

Whole-image averages can conceal differences between smooth surfaces and texture. On held-out images at width 256, computed masks improve textured regions by 0.43\,dB on average, whereas learned masks improve boundaries by 0.12\,dB. The latter estimate is imprecise. As Figure~\ref{fig:width} shows, all four boundary estimates at the two larger widths favor joint optimization, even where the whole-image average favors computed masks.

Before the comparison, we set a practical tolerance of 0.3\,dB. For each dataset and width, the mean difference minus one standard error had to be at least $-0.3$\,dB for whole-image, smooth and boundary PSNR, with neither initialization losing more than 0.5\,dB overall. At width 256 on Open Images, for example, the boundary estimate of $-0.12$\,dB has a standard error of 0.28\,dB. Its lower endpoint is $-0.40$\,dB. None of the four wider comparisons meets the joint criterion. The small average differences support precomputation when overall quality and fitting time are the priorities. The evidence is less conclusive for applications sensitive to boundary errors.

\subsection{What does joint optimization contribute?}
\label{sec:joint}

If the learned masks locate detail more accurately at width 128, can we reuse them on the same image? We restarted each backbone from its original weights with the final masks fixed. Every image lost accuracy. Mean PSNR fell by 1.86 and 1.80\,dB across the two initializations, over four times the loss with computed masks (Table~\ref{tab:replay}).

\begin{table}[t]
\centering\small
\tablerules
\setlength{\tabcolsep}{3pt}
\begin{tabular*}{\linewidth}{@{\extracolsep{\fill}}lIrr@{}}
\toprule
Masks supplied to the backbone & Init. 1 & Init. 2\\
\midrule
Computed from the image & $-0.43$ & $-0.38$\\
Final learned masks, fixed & $-1.86$ & $-1.80$\\
Sequence from same initialization & $0.00$ & $0.00$\\
Sequence from other initialization & $-2.07$ & $-2.08$\\
\bottomrule
\end{tabular*}
\caption{\textbf{Reusing masks at width 128.} Mean whole-image PSNR difference in dB from joint optimization on 12 Kodak images. Each column fixes the initialization of the receiving network. For each band and snapshot we rescale the transferred mask $m$ to $\operatorname{clip}_{[0,1]}(m\bar m_{\rm own}/\max(\bar m,10^{-8}))$. Bars denote spatial means.}
\label{tab:replay}
\end{table}

The final mask may be appropriate for the weights at the end of fitting but poorly suited to earlier iterations. To separate the effect of the changing mask from the computation of mask gradients, we recorded 22 snapshots during joint optimization. We interpolated between successive snapshots and supplied the resulting masks to a new fit without a grid or decoder. With the original backbone initialization at width 128, replay reproduced whole-image PSNR to the reported precision. Replaying a sequence recorded with another initialization of the same image failed to recover the improvement, even after rescaling each band by its mean gain ratio.

The transfer failure depends on which weights change. On the 12 Kodak images at width 128, changing only the grid initialization once reduced replay PSNR by 0.08\,dB relative to the original joint fit. At width 256, however, even the original sequence lost 0.71\,dB relative to joint optimization. Increasing the snapshot count from 22 to 107 changed replay PSNR by less than $0.001$\,dB. The cause remains open. These experiments establish that the evolution of spatial gains can matter at width 128. They leave open how to predict a suitable sequence before fitting.

\subsection{Allocating additional parameters}
\label{sec:add}

The hash grid introduces additional parameters for each image, and a larger grid can represent finer spatial variations. We varied the maximum number of entries per level while keeping the backbone width at 128. As Table~\ref{tab:grid} shows, increasing the table size improved reconstruction even in smooth regions. In particular, at the smallest size the gain over a fixed mask was negligible in these regions. Here we use the same square high-pass filter throughout the grid experiment. Its fixed masks differ from those in Table~\ref{tab:quality}.

\begin{table}[t]
\centering\small
\tablerules
\setlength{\tabcolsep}{3pt}
\begin{tabular*}{\linewidth}{@{\extracolsep{\fill}}lIrrrr@{}}
\toprule
Entries per level & $2^8$ & $2^{10}$ & $2^{12}$ & $2^{14}$\\
\midrule
Whole image & $+1.43$ & $+0.71$ & $-0.54$ & $-1.56$\\
Smooth & $-0.02$ & $-0.89$ & $-2.15$ & $-2.93$\\
\bottomrule
\end{tabular*}
\caption{\textbf{Effect of hash table size.} Computed minus learned PSNR in dB on Kodak at width 128, averaged over two initializations. The fixed baseline here uses a square filter. The default grid uses $2^{12}$ entries per level.}
\label{tab:grid}
\end{table}

Does the grid need to modulate the embedding to provide this improvement? We returned to the circular filter, kept the computed masks and replaced the grid decoder's output layer with a linear map to three color channels, adding its prediction to the backbone output. At width 128 this alternative improved PSNR over computed masks alone by 2.11\,dB on Kodak and 2.07\,dB on Open Images. Learning the input masks instead improved PSNR by 0.41 and 0.89\,dB on the same initializations. Here the held-out comparison uses only the first initialization.

The grid predicts color effectively when trained to do so. Whether it encodes color when trained to predict masks remains unclear. The grid size controls which spatial patterns the model can represent. Replay tests how well a given sequence of patterns suits a particular backbone.

Equation~\eqref{eq:gain} suggests why the two effects may interact. At a roof edge, two backbones can differ both in the residual and in how opening a band changes the predicted color. The reconstruction gradient lets a learned mask respond to both. A computed mask assigns the same gain to both networks. Replay is consistent with this account, but it does not measure local alignment directly. How much this adaptation contributes to the effective capacity of a narrow network remains open.

\section{Conclusion}

Spatial masks give SASNet control over where each frequency band contributes to a photograph. We can recover much of their benefit by estimating how far the lower bands reach through the sine layers and measuring local detail beyond that reach. Four radii calibrated on six photographs suffice to compute the input masks for our two natural image collections.

With hidden gates fixed, precomputation saves time at every step. At widths 192 and 256 the mean whole-image cost on held-out photographs is 0.08\,dB. Boundary errors remain a concern. At width 128, even the final masks learned for the same photograph lose much of their value when applied from the outset. How the changing gains interact with the developing frequency response of a narrow backbone remains open. Predicting that evolution from the image could bring the benefits of joint fitting to smaller networks.

\clearpage
{\small\bibliographystyle{ieeenat_fullname}\bibliography{refs}}
\clearpage
\appendix
\section*{Supplementary material}
\section{Estimating spectral power from fitted weights}
\label{app:spectrum}

\subsection{Power of frequency combinations}

We describe the spectral model used to choose the four radii in Table~\ref{tab:reach}. The model concerns a network with constant gains, where lower bands are fully open and the remaining bands are closed. For each such network the active input indices form a set $I$. When gains vary across the image, multiplication by a mask can itself introduce new frequencies.

Let $\theta_j$ denote the phase of input feature $j$ at a given point. For one hidden unit with bias phase $\varphi$ and coefficients $z_j=\omega_0 W_{1,ij}$, the Jacobi--Anger expansion gives
\begin{align}
 &\sin\!\left(\varphi+\sum_{j\in I}z_j\sin\theta_j\right)\nonumber\\
 &\quad=\sum_{\bm s\in\mathbb Z^{|I|}}
 \left(\prod_{j\in I}J_{s_j}(z_j)\right)
 \sin\!\left(\varphi+\sum_{j\in I}s_j\theta_j\right),
\end{align}
where $J_s$ is the Bessel function of the first kind. Each term has frequency $\sum_j s_j\n_j$. The expansion explains which frequencies may appear. Estimating their power additionally requires a model for the accumulation of terms at the same frequency.

We approximate the input phases as independent and uniform, neglect cross terms between different hidden units, and approximate the preactivations in the second sine layer as Gaussian. In the first layer we use the small-coefficient approximation $J_0(u)\simeq\exp(-u^2/4)$. These assumptions neglect, in particular, exact resonances on the integer frequency lattice and correlations acquired during training.

Define the contribution of input $j$ and the total contribution of the active inputs by
\begin{equation}
 \alpha_j=\frac{\omega_0^2}{2w}\sum_{i=1}^w W_{1,ij}^2,
 \qquad \lambda_I=\sum_{j\in I}\alpha_j .
\end{equation}
We split the contribution equally between positive and negative frequencies to obtain the probability measure
\begin{equation}
 \mu_I=\frac{1}{2\lambda_I}\sum_{j\in I}\alpha_j
       (\delta_{\n_j}+\delta_{-\n_j}) .
\end{equation}
For a spatial displacement $\bm\tau$, its Fourier transform $\widehat\mu_I(\bm\tau)$ is a weighted average of cosines with arguments $2\pi\n_j^\top\bm\tau/P$. The covariance of the first preactivation is approximated by $\lambda_I\widehat\mu_I(\bm\tau)$.

For two zero-mean Gaussian variables $u,v$ with equal variance $\lambda$ and covariance $C$, the product identity for sines gives
\begin{align}
 2\,\mathbb E[\sin(u+\varphi)\sin(v+\varphi)]
 &=e^{C-\lambda}\nonumber\\
 &\quad-\cos(2\varphi)e^{-C-\lambda}.
\end{align}
The first term, with $C=\lambda_I\widehat\mu_I$, gives the simplified correlation map $G_\lambda(t)=\exp(\lambda(t-1))$. Its power series has Poisson coefficients. The second term weights even and odd orders differently according to the bias phase. We omit this bias correction in both layers. We replace unit-specific covariances by their layer averages before applying each nonlinear map. This mean-field approximation discards variation across units.

With $\gamma_2=\omega_0^2\|W_2\|_F^2/(2w)$ for the second sine layer, the normalized correlation in this model is
\begin{equation}
 G_{\gamma_2}\!\left(G_{\lambda_I}
    \!\left(\widehat\mu_I(\bm\tau)\right)\right).
\end{equation}
Equivalently, draw $L$ from a Poisson distribution of mean $\gamma_2$, then draw $Q$ conditional on $L$ from a Poisson distribution of mean $L\lambda_I$. The probability of the sum of $Q$ independent samples from $\mu_I$ gives the approximate spectrum
\begin{equation}
 S_{<k}(\n)\ \propto\
 \sum_{q\geq 0}\Pr(Q=q)\,\mu_I^{*q}(\n).
\end{equation}
Here $I$ contains the features of bands below $k$, and $\mu_I^{*0}$ is a point mass at zero. We exclude all mass at zero, including cancellations among nonzero frequencies, before computing the percentile in Eq.~\eqref{eq:reach}.

\begin{table*}[t]
\centering\small
\tablerules
\setlength{\tabcolsep}{3pt}
\begin{tabular*}{\linewidth}{@{\extracolsep{\fill}}lrIrrrrIrrrr@{}}
\toprule
& &\multicolumn{4}{cI}{Initialization 1}&\multicolumn{4}{c}{Initialization 2}\\
\cmidrule(lr){3-6}\cmidrule(l){7-10}
Dataset & Width & Image & Smooth & Boundary & Texture & Image & Smooth & Boundary & Texture\\
\midrule
\multirow{3}{*}{Kodak} & 128 & $-0.43$ & $-1.39$ & $-1.39$ & $-0.39$ & $-0.38$ & $-1.24$ & $-1.29$ & $-0.35$\\
 & 192 & $+0.44$ & $-0.15$ & $-0.27$ & $+0.31$ & $+0.45$ & $-0.09$ & $-0.29$ & $+0.33$\\
 & 256 & $+0.50$ & $+0.07$ & $-0.39$ & $+0.19$ & $+0.57$ & $+0.17$ & $-0.15$ & $+0.27$\\
\midrule
\multirow{3}{*}{Open Images} & 128 & $-0.89$ & $-1.15$ & $-1.23$ & $-0.94$ & $-0.79$ & $-1.16$ & $-1.10$ & $-0.70$\\
 & 192 & $-0.10$ & $-0.21$ & $-0.30$ & $+0.07$ & $-0.06$ & $-0.17$ & $-0.25$ & $+0.16$\\
 & 256 & $-0.08$ & $+0.01$ & $-0.14$ & $+0.39$ & $-0.08$ & $+0.09$ & $-0.11$ & $+0.46$\\
\bottomrule
\end{tabular*}
\caption{\textbf{Effect of weight initialization.} PSNR differences in dB for computed minus learned masks after 5,000 steps, with one common frequency draw at each width. The two initialization columns give paired means over the same images.}
\label{tab:seeds}
\end{table*}

\subsection{Calibration on natural photographs}

We used Kodak images 11, 13, 15, 17, 19 and 21. For each image we took the checkpoint at step 12,000 of a 20,000-step fit of an unmasked width-128 network. We used full-image Adam with the learning rate decaying exponentially from $10^{-4}$ to $10^{-5}$ over 20,000 steps. Both hidden layers had unit gains. A constant gain $a$ after the first sine would scale $\gamma_2$ by $a^2$ at fixed weights. The $0.5$ gates apply only to the subsequent comparisons, which reuse the calibrated radii. Reusing these checkpoints avoids repeating the fits for each target. Starting from scratch would incur the cost of obtaining the six calibration networks.

The five bands contain 64, 9, 12, 20 and 23 features in the calibration embedding. Relative to the initialization value $1/128$, the average first-layer contributions $\alpha_j$ in the five groups were 4.36, 2.20, 1.34, 0.82 and 0.45 times as large, respectively. The estimated $\gamma_2$ ranged from 5.83 to 7.36. We assign every feature in a band its mean contribution and use $\gamma_2\simeq6.6153$. To evaluate the model, we place the signed frequencies on a $1024\times1024$ grid, apply the two correlation maps in the Fourier domain and invert the transform to recover the spectral mass. These values concern this embedding, image distribution and training regime. The measurements in Table~\ref{tab:quality} test reuse of the radii within natural photographs.

\textbf{Sensitivity of the radii.} Repeating the calibration six times, each time omitting one checkpoint, gives ranges of 35--37, 45--47, 62--65 and 87--95 for $R_1$ through $R_4$. Doubling the Fourier grid size along each axis leaves all four radii unchanged. The choice of percentile matters more. With all six checkpoints, the 85th percentile gives $(32,41,56,80)$ and the 95th gives $(42,54,76,109)$. These checks quantify variation in the cutoffs. We did not refit images at the alternative cutoffs.

\section{Image evaluation}

\textbf{Input frequencies.} For each width $w$ we start with the two coordinate unit vectors. We draw $w/2-2$ more vectors from the nonzero integer points in $[0,8]\times[-8,8]$. We then draw $w/2$ vectors outside that low band on a grid starting at $(0,-65)$ with both coordinates bounded above by 65 and stride $\lceil\sqrt{(65^2-8^2)/(w/2)}\rceil$. Both draws use NumPy's default generator initialized once with seed 42, sampling without replacement from lexicographically ordered candidates. The high-band counts are $(9,12,20,23)$, $(9,21,28,38)$ and $(13,29,39,47)$ at the three widths.

\textbf{Held-out photographs.} We resized 24 reserved color images from Open Images to a long side of 768 pixels by bicubic interpolation. We retained the 22 images with a short side of at least 512 pixels and took a centered crop of that size along the short axis. We used these Open Images identifiers at every width.
\begin{center}
\small\ttfamily
\begin{tabular}{@{}ll@{}}
000fa30892ace474 & 74bb82c65f7c57ec\\
020ad6731e0b1e5c & 8988df865b7c9c13\\
0305b09fdde087e2 & 8d92248bbb35a456\\
104541c534e19549 & 9809f6fe0653d8a9\\
1c34e71405651d8c & 9d46f671b04cb8b7\\
21fb20453170f88b & a49ac330d64e40de\\
28f70044272b0cd0 & b650bb06b37e5e67\\
364ef3b775bc5b61 & b911f9ea6608c9f9\\
3e11cb76737b4bd8 & caa2db304870ddab\\
56ba1adf3a6a01ce & dd58a32621fef176\\
6283eea0262d90b1 & e3f8423c308459a3\\
\end{tabular}
\end{center}

\textbf{Local bandwidth.} We measure the residual energy above a square frequency cutoff, averaging squared high-pass responses over RGB and smoothing with a Gaussian of standard deviation 8 pixels. At each pixel we estimate the first cutoff where the energy falls to $10^{-4}$. This bandwidth map is computed from the target independently of the predicted image. Its spatial scale and threshold differ from those used to construct the masks.

\textbf{Regions.} Pixels with bandwidth at most 65 embedding units are smooth. Other pixels within Euclidean distance 12 pixels of this set form the boundary region. Among the remaining pixels, those above 260 units are textured. Intermediate pixels contribute to whole-image PSNR. A region must occupy at least 1\% of an image for that image to contribute to its score. Smooth, boundary and textured scores include 9, 9 and 12 Kodak photographs and 17, 18 and 19 Open Images crops, respectively.

\textbf{Targets.} Whole-image PSNR uses the floating-point fit and original RGB target. We compute regional scores against a non-local means estimate of the target to reduce the influence of grain. We use fast non-local means in scikit-image with $5\times5$ patches and search radius 6. We set the noise level $s$ to the mean of the three channel estimates from \texttt{estimate\_sigma} and use $h=0.8s$. Regional scores include quantization error. We read the saved 8-bit predictions at the centers of their quantization bins, $(v+0.5)/255$ for stored value $v$. In a separate Kodak check at width 128, replacing the denoised reference with a wavelet estimate reduced the learned masks' smooth-region advantage from about 1.3 to 0.85\,dB.

\textbf{Paired comparisons.} Table~\ref{tab:seeds} gives the two initializations separately. If $d_{is}$ is a difference on image $i$ at initialization $s$, the standard errors in Figure~\ref{fig:width} are the sample standard deviation of $(d_{i1}+d_{i2})/2$ across eligible images divided by the square root of the number of images. The one-standard-error condition is a prespecified decision rule. It does not have the interpretation of a formal equivalence test. Some second-initialization Kodak comparisons span RTX A4000 and A5000 GPUs.

\section{Additional comparisons}

\subsection{High-pass filter and energy floor}

The square filter passes frequencies with $\|\bm q\|_\infty>R_k$ and uses the same normalization as the circular filter. At width 128 the circular filter improves smooth-region and boundary PSNR on Open Images by 0.67 and 0.97\,dB, respectively, with improvements on 16 of 17 and 16 of 18 eligible images. At width 256 the square filter instead improves whole-image PSNR by 0.21\,dB, while the circular filter retains an advantage in smooth regions and at boundaries. Both comparisons use the first initialization.

The energy floor counteracts amplification of weak responses by per-band normalization. In a separate test on six Kodak images at width 256, removing the floor reduced smooth-region PSNR by 1.5\,dB. This test used a square filter and a Gaussian scale of 2 pixels. Its magnitude need not carry over to the circular filter at 0.5 pixels.

\subsection{Capacity of the mask network}

The grids in Table~\ref{tab:grid} contain approximately 3.3, 10.2, 29.5 and 66.3 thousand trainable grid parameters. Changing the table size also changes how often spatial locations share an entry.

As a separate comparison, a width-192 network with the square filter has 74.9 thousand trainable parameters. The width-128 joint model has 73.2 thousand allocated parameters, about 64 thousand of which receive gradients in the input-only setting. The wider network improves whole-image PSNR by 3.95\,dB on Kodak. It also changes the backbone and retains image-dependent masks outside the parameter count. This comparison concerns how to allocate weights during fitting and gives no estimate of compression performance.

\newpage
For the additive control in Section~\ref{sec:add}, we keep the computed masks, replace the decoder output with a zero-initialized linear map from 48 features to RGB and add its output to the backbone prediction. The branch has about 800 fewer parameters than in joint mask training. Both models use the same grid and decoder learning rates. The additive branch improved smooth, boundary and textured PSNR by 1.99, 1.91 and 2.28\,dB on Kodak (two initializations) and 2.11, 1.88 and 2.25\,dB on Open Images (first initialization), relative to computed masks alone. The direct color prediction improved whole-image PSNR over the computed masks alone on all 12 Kodak and 22 Open Images inputs when averaged over the available initializations.

\subsection{Temporal controls}

We recorded masks at steps 0, 10, 20, 30, 40, 50, 75, 100, 125, 150, 200, 250, 300, 400, 500, 750, 1,000, 1,500, 2,000, 3,000, 4,000 and 5,000. Replay uses linear interpolation in time and supplies the resulting masks without gradients. The width-256 replay check uses the first initialization. Freezing the final masks at that width costs 0.86 and 0.80\,dB for the two initializations.

We also switched to the final learned masks after 1,000 steps of joint training at width 128. The remaining fit differed from joint optimization by only 0.01\,dB. Switching to another initialization's final masks cost 1.93\,dB relative to this switch. Halving the original final masks also cost 1.84\,dB. Sensitivity to a switch therefore does not by itself isolate an effect of initialization. As a positive control on 12 Kodak images at width 128 (first initialization), we interpolated from a uniform gain of 0.5 to the final learned masks over 300 steps. Relative to using those final masks from step zero, the gain was 0.22\,dB, below the prespecified 0.9\,dB threshold.

\clearpage
\subsection{Frequency content of the remaining error}
\label{app:errors}

A gap in smooth-region PSNR can arise from missing weak image detail or from oscillations introduced by the fit. We examine the extent to which the error shares the frequency structure of the target. To select smooth areas independently of the mask filters, we smooth the channel mean of the sum of squared horizontal and vertical forward differences with a Gaussian of standard deviation 4 pixels. We retain $64\times64$ windows in which this value stays below $6.34459\times10^{-4}$. Eight Kodak images have at least four such windows.

For each window we subtract the mean luminance, apply a separable Hann window and compute Fourier coefficients $Y$ and $E$ of the original target and reconstruction error. At each frequency we project the error onto the target across windows of the same image. With bars denoting window averages, the projected and residual powers are
\begin{equation}
 P_{\parallel}=\frac{|\overline{E Y^*}|^2}{\overline{|Y|^2}},
 \qquad P_\perp=\overline{|E|^2}-P_{\parallel}.
\end{equation}
We set the projected power to zero for a zero denominator. The residual captures error that a common complex multiple of the target coefficient cannot explain.

\begin{figure}[!ht]
\centering
\includegraphics[width=\linewidth]{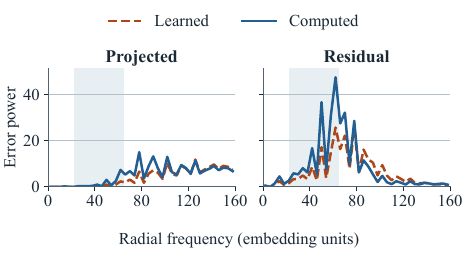}
\caption{\textbf{Luminance error in smooth windows at width 128.} Curves sum power in radial bins of four embedding units over the eight photographs and average over two initializations. Shading marks frequencies from 22 to 65. The largest separation occurs in the residual component.}
\label{fig:spectrum}
\end{figure}

As shown in Figure~\ref{fig:spectrum}, much of the excess error with computed masks is concentrated in the residual component at frequencies below the highest input frequency. This is consistent with the visible oscillations in Figure~\ref{fig:errors}. The decomposition cannot locate their origin. The calibration model omits the sidebands created when a spatially varying mask shifts carrier power into nearby frequencies. Such shifts could contribute to the residual, as could harmonics generated by the sine layers. In a separate comparison, opening all bands reduced residual power in the shaded interval relative to learned masks while increasing power above it.

\section{Timing protocol}

We measured GPU step times with CUDA events. The one-time mask computation is the median of five measurements after one warm-up. On a second photograph, Kodak 21, computed and learned masks took 23.45 and 40.06\,ms per step at width 128, and 53.57 and 74.53\,ms at width 256. At width 256, the training-loop clock over 300 steps gave 50.66 and 70.96\,ms for computed and learned masks, respectively, versus 53.81 and 74.79\,ms in Table~\ref{tab:cost}. GPU clock rates varied across interleaved processes under the power cap. In two isolated passes on Kodak 21, the corresponding CUDA times were 53.70 and 53.82\,ms for computed masks and 74.81 and 74.84\,ms for learned masks.

\textbf{Cache size.} At $768\times512$ pixels the two cached arrays of masked features require $2\times768\times512\times w$ single-precision values, or 384 and 768\,MiB at widths 128 and 256. These sizes cover only the sine and cosine arrays.

\textbf{Estimated budgets.} We replace only the grid's forward and backward costs with a fused implementation measured on random coordinates. The decoder and embedding operations retain their original costs. The shorter joint fits use their own annealing schedules. Against these fits, computed masks at 5,000 steps yield differences of $-0.09$ and $-0.04$\,dB at width 128, and $+0.84$ and $+0.92$\,dB at width 256 on Kodak. The fused grid was timed separately from the full network.

\end{document}